\documentclass[letterpaper]{article}
\usepackage[preprint]{aaai2027}
\usepackage[hyphens]{url}
\usepackage{graphicx}
\usepackage{natbib}
\usepackage{caption}
\usepackage{booktabs}
\usepackage{amsmath}
\usepackage{amssymb}
\usepackage{acronym}
\acrodef{BCG}{ballistocardiography}
\acrodef{CI}{confidence interval}
\acrodef{ECG}{electrocardiogram}
\acrodef{EEG}{electroencephalography}
\acrodef{GPU}{graphics processing unit}
\acrodef{MAE}{mean absolute error}
\acrodef{PPG}{photoplethysmography}
\acrodef{PSG}{polysomnography}
\acrodef{SD}{standard deviation}
\acrodef{SE}{squeeze-and-excitation}
\acrodef{ST}{session transformer}
\acrodef{WSD}{warmup--stable--decay}
\graphicspath{{figures/}}

\title{BCG-FM 2: Poly-Window Contrastive Learning for Estimating Biological Age from Ambient Cardiac Health Sensing}
\author{
    Alex Fedorov,
    Magnus Ruud Kjaer,
    Haejun Han,
    David Q. Sun
}
\affiliations{
    AI/ML, Eight Sleep
}

\begin{document}

\maketitle

\begin{abstract}
Ambient bed \ac{BCG} captures mechanical signals from heartbeats, breathing, and body movements during sleep.
A foundation model for bed \acs{BCG} (BCG-FM) showed that frozen features learned from pairs of windows can be used to estimate age.
We introduce BCG-FM 2, which extends this approach with poly-view contrastive pretraining across several windows from a user's nights.
BCG-FM 2 uses a revised encoder with attention pooling and an updated optimization procedure.
For test users aged 18--70, a linear ridge probe on frozen BCG-FM 2 features yields a person-level mean absolute error of \textbf{3.27} years.
Among test users with at least six nights, BCG-FM 2 reaches BCG-FM's six-night accuracy with just one or two nights,
and its error falls further as more nights are averaged.
BCG-FM 2 reaches an overall test error of \textbf{2.97} years, between the 2.43 and 3.19 years reported
in state-of-the-art studies of age estimation from wearable \ac{PPG}.
\end{abstract}

\begin{figure}[!t]
\centering
\includegraphics[width=\columnwidth]{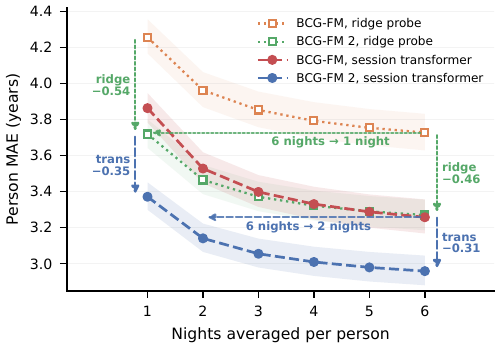}
\caption{\textbf{BCG-FM 2 reaches BCG-FM's six-night accuracy with fewer nights.}
Person-level \acs{MAE} (years) across 4{,}057 test users aged 18--70 with at least six nights.
Night sampling and averaging follow Section~\ref{sec:downstream_evaluation}. Shading shows 95\% user-bootstrap intervals.
Vertical dotted arrows compare the two encoders with ridge probes. Vertical dashed arrows compare the two read-outs on BCG-FM 2.
Horizontal arrows mark the comparison with BCG-FM at six nights for each read-out.}
\label{fig:nights}
\end{figure}

\acresetall
\section{Introduction}
\label{sec:introduction}
A bed sensor records \ac{BCG} during habitual sleep at home, providing repeated observations of resting cardiac and respiratory activity.
We ask how accurately age can be estimated from a few nights of these recordings.

Previous studies estimate age from \acp{ECG} \citep{attia2019age,lima2021deep}, sleep recordings \citep{brink2022age,zhang2024brain},
and wrist \ac{PPG} \citep{miller2025wearable}, typically using clinical recordings or wearable sensors.
The gap between predicted age and age at recording has been associated with disease and mortality \citep{lima2021deep,brink2022age,miller2025wearable}.

A foundation model for bed \acs{BCG} (BCG-FM) showed that frozen features learned through contrastive pretraining can estimate age and predict health conditions
\citep{kjaer2026bcg}. It pairs two one-minute windows from different nights of the same user, giving each window a single positive.
Contrastive pretraining encourages an encoder to learn features shared by positive windows
\citep{tian2020makes,von2021self}.
Two windows can share stable person-level characteristics as well as momentary states such as posture or breathing rate.

We draw on the principle of slow feature analysis \citep{wiskott2002slow}, which seeks representations that change slowly as the observed signal varies.
In BCG-FM 2, each window has several positives drawn from distinct minutes across a user's nights.
This sampling aims to vary momentary states while preserving information that persists across nights.
The design builds on poly-view learning \citep{shidani2024poly} and poly-window learning for \acs{ECG} \citep{yuan2025learning}.

Our contributions are:

\noindent(1) \textbf{Poly-window contrastive learning for bed \acs{BCG}.} We extend same-user contrastive pretraining from pairs to six windows
drawn from distinct minutes across nights. Matching short crops to whole minutes gives each window multiple positives and encourages the encoder to learn features that persist across nights.

\noindent(2) \textbf{Finer temporal resolution with faster training.} A revised encoder represents each minute at half-second intervals and uses attention pooling
to combine information across tokens. Under the same window recipe, it takes less time per training step than BCG-FM's encoder at one-second intervals.

\noindent(3) \textbf{Age estimation with fewer nights.} BCG-FM 2 reaches BCG-FM's six-night accuracy with one or two nights (Fig.~\ref{fig:nights}).
Its frozen features lower age error with both a linear ridge probe and a \ac{ST}, reaching a person-level \ac{MAE} of 2.97 years with the latter
for test users aged 18--70. This error lies between the 2.43 and 3.19 years reported in state-of-the-art studies of age estimation from wearable \acs{PPG} \citep{miller2025wearable,abbaspourazad2023large}.

\begin{figure*}[!t]
\centering
\includegraphics[width=\textwidth]{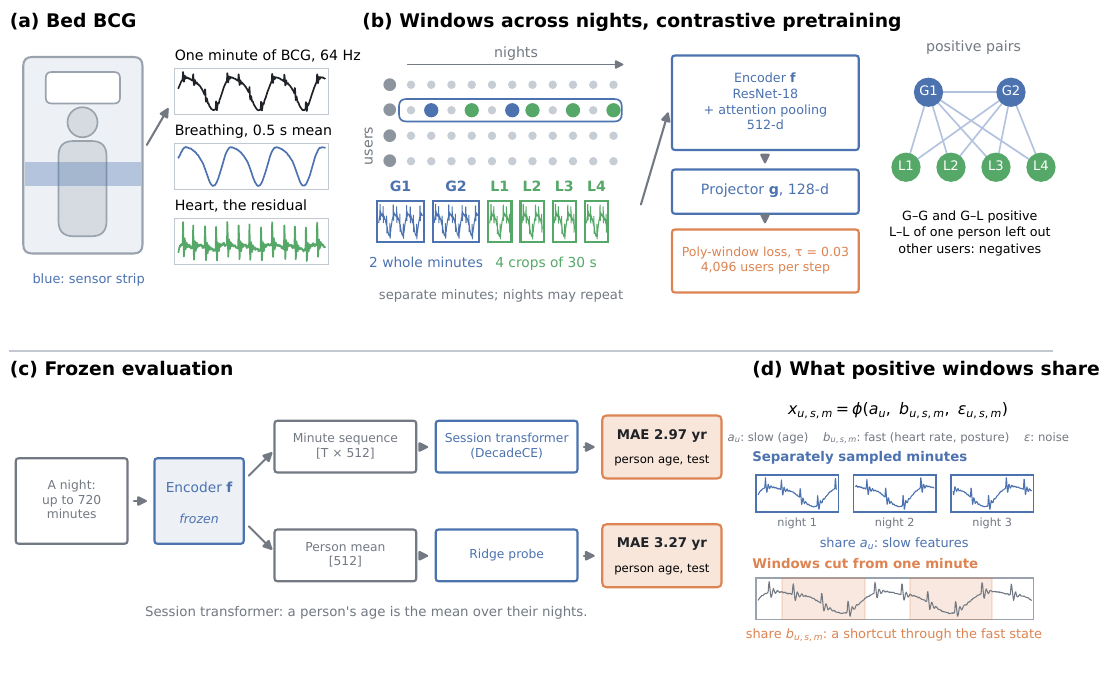}
\caption{\textbf{Overview of BCG-FM 2.} (a) Bed \acs{BCG} is split into breathing and cardiac channels.
(b) Six windows come from six distinct minutes of a user's nights: two whole-minute global windows (G) and four
30-second local crops (L). Same-user pairs containing at least one global window are positives, while other users provide
negatives. (c) The session transformer takes a sequence of frozen minute features from one night. The ridge probe takes the mean of a user's nightly mean features.
(d) Slow person-level state $a_u$ and fast momentary state $b_{u,s,m}$
(Eq.~\ref{eq:generative}). Distinct-minute sampling aims to vary the fast state while retaining slow information.}
\label{fig:method}
\end{figure*}

\section{Related Work}
\label{sec:related_work}
\subsection{Biological Age from Physiological Signals}
\label{sec:biological_age}
\noindent ECG-age and ECGFounder estimate age from 12-lead \acp{ECG} \citep{lima2021deep,li2025electrocardiogram}.
Sleep-age models and SleepFM use overnight \ac{PSG} \citep{brink2022age,thapa2026multimodal},
while brain-age models use sleep \ac{EEG} \citep{zhang2024brain}.
Wearable models, including PpgAge, estimate age from wrist \ac{PPG} \citep{abbaspourazad2023large,miller2025wearable}.
These models use age at recording as the prediction target. Prior studies use the gap between predicted and recorded age to study biological aging.
This gap has been associated with mortality in \ac{ECG}
and sleep studies \citep{lima2021deep,brink2022age}, and with disease and behavior in PpgAge \citep{miller2025wearable}.
BCG-FM estimates age from ambient bed \ac{BCG} \citep{kjaer2026bcg}.

\subsection{Foundation Models for Physiological Signals}
\label{sec:foundation_models}
\noindent Self-supervised models learn features from large collections of wearable and sleep signals
\citep{abbaspourazad2023large,pillai2025papagei,thapa2026multimodal}. General time-series
foundation models learn from many signal domains \citep{pmlr-v235-goswami24a,ansari2024chronos}.
BCG-FM uses self-supervised pretraining for bed \ac{BCG} and estimates age from frozen features
\citep{kjaer2026bcg}. We evaluate general time-series and \acs{PPG} models as frozen-feature baselines using the same ridge regression procedure.

\subsection{Slow Features and Windows as Views}
\label{sec:slow_features_and_windows_as_v}
Slow feature analysis extracts slowly varying features of a signal \citep{wiskott2002slow}, and later work trains deep
networks with temporal coherence or time-contrastive objectives \citep{mobahi2009deep,hyvarinen2016unsupervised}.
In video, \citet{feichtenhofer2021large} encourage features that persist over time by matching different clips from the same video.
Patient contrastive learning pairs \ac{ECG} recordings from the same patient, and CLOCS uses temporal segments, \ac{ECG} leads and patient identity to define positive pairs
\citep{diamant2022patient,kiyasseh2021clocs}. Poly-window
learning draws several windows from one \ac{ECG} recording \citep{yuan2025learning}, and BCG-FM pairs windows from two nights of one
user \citep{kjaer2026bcg}.

\subsection{Poly-View and Multi-Crop Objectives}
\label{sec:poly_view_and_multi_crop_objectives}
SimCLR learns from pairs of views \citep{chen2020simclr}. Poly-view learning uses several positives jointly
\citep{shidani2024poly}, and multi-crop training compares smaller local views with larger global views \citep{caron2020swav,caron2021dino}.
Work on view selection relates learned features to the information shared by positive views
\citep{tian2020makes,von2021self}.
BCG-FM 2 combines these ideas by pairing several short crops with whole minutes sampled across a user's nights.

\section{Method}
\label{sec:method}

\subsection{Self-Supervised Pretraining}
\label{sec:self_supervised_pretraining}
\paragraph{Input.}
We follow the signal preprocessing of BCG-FM \citep{kjaer2026bcg}. A piezoelectric bed sensor records \ac{BCG} at 500\,Hz,
and the signal is downsampled to 64\,Hz. We
cut the recording into 60-second segments of $T=3{,}840$ samples, which we call \emph{minutes}. We split each minute into a
breathing channel $b$ and a cardiac channel $c$,
\begin{equation}
 b=\operatorname{MA}_{0.5\,\mathrm{s}}(r),\qquad c=r-b,
 \qquad x=[\operatorname{z}(b),\operatorname{z}(c)],
 \label{eq:channels}
\end{equation}
where $r$ is the raw minute, $\operatorname{MA}$ is a moving average and $\operatorname{z}$ standardizes a channel
within the minute. The moving average attenuates the cardiac component, leaving breathing, slow motion, and residual cardiac activity.
We use only minutes when a user is on the recorded side of the bed.

\paragraph{Slow features.}
We model a minute as the output of a slow state, a fast state and noise,
\begin{equation}
 x_{u,s,m}=\phi(a_u,\ b_{u,s,m},\ \varepsilon_{u,s,m}),
 \label{eq:generative}
\end{equation}
where $x_{u,s,m}$ is minute $m$ of user $u$'s night $s$. The slow state $a_u$ represents properties that change over months, including
age. The fast state $b_{u,s,m}$ captures momentary physiology and posture. The term $\varepsilon_{u,s,m}$ accounts for sensor and other noise.
Contrastive pretraining encourages an encoder to learn features shared by positive windows
\citep{tian2020makes,von2021self}. Two windows cut from the same minute share the fast state, which the encoder could use to match them.
Guided by slow feature analysis \citep{wiskott2002slow}, we draw windows from distinct minutes across a user's nights to vary the fast state
while retaining information about the slow state.

\paragraph{Windows.}
During pretraining, the BCG-FM 2 encoder uses several \emph{windows}
from each user's nights as views in multi-crop training \citep{caron2021dino}. A \emph{global
window} is a whole minute. A \emph{local window} is a 30-second crop of a minute at a random offset.
Cropping gives the encoder a partial view, as in masked pretraining \citep{he2022masked,assran2022masked}, while using standard convolutions.
We chose the 30-second length in short pretraining runs
(Section~\ref{sec:window_design}).

For
each user, we draw $V=V_g+V_l$ windows from $V$ distinct minutes across at least two nights.
It samples one minute per night where possible and fills any remaining places with other distinct minutes.
$V_g$ of these minutes, chosen at random,
give the global windows. Each of the other $V_l$ minutes gives one local window (Fig.~\ref{fig:method}b). We use
$V_g=2$ and $V_l=4$, so each user gives $V=6$ windows. We apply no additional signal augmentation.

\paragraph{Objective.}
The encoder $\mathbf{f}$ maps a window to $h=\mathbf{f}(x)\in\mathbb{R}^{512}$. A linear projector $\mathbf{g}$ maps $h$ to 128 dimensions.
We normalize the output to obtain the unit-norm vector $z\in\mathbb{R}^{128}$ used in the loss. We estimate age from $h$.

Let $u(i)$ identify the user for window $i$ and $G$ denote the set of global windows in a batch of $B$ users. For anchor $i$, the
positives and negatives are
\begin{align}
 P_i&=\{j\ne i:u(j)=u(i),\ i\in G\ \text{or}\ j\in G\},\nonumber\\
 N_i&=\{j:u(j)\ne u(i)\}.
 \label{eq:sets}
\end{align}
Within a user, global anchors use all other global and local windows as positives (G--G and G--L), while local anchors use only global windows (L--G).
A global window has $V-1=5$ positives, and a local window has $V_g=2$.
With
$\sigma_{ij}=z_i^\top z_j/\tau$, $S_i^+=\sum_{p\in P_i}\exp(\sigma_{ip})$ and $S_i^-=\sum_{n\in N_i}\exp(\sigma_{in})$,
the loss over the $VB$ windows of the batch is
\begin{equation}
 \ell_i=-\log\frac{S_i^+}{S_i^++S_i^-}+\log|P_i|,
 \qquad\mathcal{L}=\frac{1}{VB}\sum_i\ell_i.
 \label{eq:loss}
\end{equation}
We adapt the poly-window loss of \citet{yuan2025learning} to the positive sets in Eq.~\ref{eq:sets}, combining several positives as in poly-view learning
\citep{shidani2024poly} and using the global and local comparisons of multi-crop training \citep{caron2020swav,caron2021dino}.
BCG-FM 2 uses $\tau=0.03$ and no momentum teacher. With two global windows and no local windows, the loss reduces to the
two-view loss of SimCLR \citep{chen2020simclr}.

\paragraph{Encoder.}
Our encoder uses a 1D ResNet-18 trunk \citep{yuan2025learning} (Table~\ref{tab:arch} in the appendix), followed by two transformer blocks for attention pooling.
The trunk uses a finer token spacing, GroupNorm with weight standardization, and squeeze-and-excitation.

\emph{Resolution.}
The stem and four stages use a total stride of 32, giving 120 tokens per minute with 0.5-second spacing.
The BCG-FM encoder uses a total stride of 64, giving 60 tokens per minute with one-second spacing.
The shorter spacing gives a finer temporal representation of cardiac activity.
The BCG-FM EfficientNet can also run at
stride 32. We use our encoder for faster training steps at this resolution (Section~\ref{sec:training_cost}).

\emph{Normalization.} Every convolution in the stem and residual blocks is weight-standardized \citep{qiao2019micro},
and these blocks use GroupNorm with 32 groups \citep{wu2018group}. GroupNorm computes statistics within each sample,
and weight standardization normalizes each filter's weights. BatchNorm, by contrast, shares statistics across the views
in a batch, which leaks information the model can exploit as a shortcut \citep{he2020momentum}. SimCLR reduces this leak
by synchronizing BatchNorm statistics across \acp{GPU} \citep{chen2020simclr}, while GroupNorm needs no cross-\ac{GPU}
synchronization.

\emph{Channel reweighting.} Each residual branch ends with squeeze-and-excitation \citep{hu2018squeeze}, which reweights channels based on the input window.

\emph{Attention pooling.}
Attention pooling combines information across tokens before averaging. This design is inspired by the Set Transformer \citep{lee2019set}, which applies self-attention blocks to the elements of a set before pooling. For a whole minute, let $E\in\mathbb{R}^{120\times
512}$ be the token map of stage 4 and $P$ the sinusoidal positional encodings. Attention pooling computes
\begin{align}
 H_0&=E+P,\nonumber\\
 H_l'&=H_{l-1}+\operatorname{MHA}(\operatorname{LN}(H_{l-1})),\quad l=1,2,\nonumber\\
 H_l&=H_l'+\operatorname{MLP}(\operatorname{LN}(H_l')),\nonumber\\
 h&=\tfrac{1}{120}\textstyle\sum_{t=1}^{120}\operatorname{LN}(H_2)_t,
 \label{eq:pool}
\end{align}
where MHA is eight-head self-attention \citep{vaswani2017attention}, MLP is a feed-forward network with a hidden width of
1{,}024, and LN is layer normalization. About half of the 8.14M parameters of the
encoder are in the attention pooling.

\paragraph{Optimization.}
We pretrain BCG-FM 2 on eight A100 \acp{GPU} with 4{,}096 users (24{,}576 windows) per step, in bfloat16. The optimizer is SOAP
\citep{vyas2025soap} with a peak learning rate of 0.012. We use square-root scaling as a heuristic \citep{malladi2022sdes},
multiplying the screen learning rate of $3\times10^{-3}$ at 256 users per step by $\sqrt{4{,}096/256}=4$.
Weight decay is 0.0133 and excludes
parameters of normalization layers (GroupNorm and LayerNorm) and all bias parameters.
The schedule is \ac{WSD} \citep{hagele2024scaling} with
a two-stage cooldown based on the multi-step schedule of DeepSeek LLM \citep{bi2024deepseek}.
The learning-rate schedule has five phases:
a linear rise from 0 to 0.012 over a quarter epoch, a constant 0.012 through epoch 35, a decay to 0.0012 over 3
epochs, a constant 0.0012 for 8 epochs and a decay to 0 over 6 epochs. Both decays follow $1-\sqrt{\cdot}$.
One epoch corresponds to approximately 3{,}170 training steps. Pretraining took about 16 hours for about 165k steps.
BCG-FM reports 88 hours for 278k steps on eight A100 \acp{GPU}. Table~\ref{tab:view_design} compares the pretraining settings of BCG-FM and BCG-FM 2.

\subsection{Downstream Evaluation}
\label{sec:downstream_evaluation}
\paragraph{Frozen features.}
The encoder stays frozen for every read-out (Fig.~\ref{fig:method}c). The session transformer takes the sequence of minute features
from one night (up to 720 minutes). The ridge probe uses the same minutes, averaging their features within nights and then across nights so that each night has equal weight.

\paragraph{Session transformer.}
We use the session transformer architecture of BCG-FM: an input projection to 256 dimensions, learned positional encodings,
two transformer layers with four heads each, and mean pooling across minutes. The session transformer predicts probabilities $p_k$ over age
bins of width $b$ years over 0--100: the released BCG-FM code uses ten decade bins ($b=10$), and BCG-FM 2 uses 100 one-year bins ($b=1$).
The target probabilities come from a Gaussian centered at age $y$ with a \ac{SD} of 5 years, renormalized over the bins
\citep{kjaer2026bcg,zhang2024brain},
\begin{equation}
 q_k(y)=\frac{\Pr(bk\le Y<bk+b)}{\Pr(0\le Y<100)},\quad
 Y\sim\mathcal{N}(y,5^2),
 \label{eq:decadece}
\end{equation}
with the loss $-\sum_kq_k\log p_k$ (DecadeCE). We predict age by interpolating the median within the bins, assuming uniform density within each bin. We train the session transformer
with AdamW \citep{loshchilov2018decoupled} at a learning rate of $10^{-4}$ with a cosine schedule for at most 60
epochs. Training stops early based on validation \ac{MAE}.
The BCG-FM session transformer uses features standardized using statistics from training users and a batch size of 64.
The BCG-FM 2 session transformer uses raw features with a batch size of 256.
We chose the one-year bins by averaging \acs{MAE} across validation age bands. For each encoder, we selected the head seed
with the lowest person-level validation \acs{MAE} at ages 18--70 among five runs. See Tables~\ref{tab:ladder_downstream} and~\ref{tab:downstream} for the read-out settings.

\paragraph{Ridge probe.}
The person mean is standardized using statistics from training users.
For each encoder, we fit a ridge probe on training users for each value of the ridge hyperparameter in the BCG-FM grid $\alpha\in\{10^{-2},10^{-1},\dots,10^{3}\}$.
We select $\alpha$ by validation \ac{MAE} and evaluate the selected ridge probe on test users once.
The selected value is $\alpha=100$ for both encoders. For each encoder, one fitted probe yields the nightly-mean ridge results in
Table~\ref{tab:headline}, Figure~\ref{fig:ridge_age}, and the night-count analysis.

\paragraph{Accuracy.}
For the session transformer, predictions and age labels are averaged over each user's nights.
The ridge probe predicts age directly from the person mean.
We report the person-level \ac{MAE} in years for users aged 18 to 70, with 95\% percentile intervals from 1{,}000
bootstrap resamples of users. Differences between two models are paired over the same users.
Throughout, stars denote $^{*}p<0.05$, $^{**}p<0.01$ and $^{***}p<0.001$,
using the test and multiple-comparison correction specified for each result.

\paragraph{Nights.}
The night-count analysis applies the ridge probe and the session transformer to each night.
For test users with at least six nights (4{,}057 of 4{,}646), we draw $k$ nights without replacement,
average their predictions and compute the absolute error against the user's mean age over all recorded nights.
For each $k$, we average errors over 200 draws per user, then across users. Intervals use the same user-bootstrap procedure as above.

\paragraph{Design screens.}
\label{sec:screens}
We compare design choices in short pretraining runs of 10k steps on one \ac{GPU} with one eighth of the source users.
We fit a ridge probe to minute features from 500 users and score the mean predicted age for each of another 500 users, using 384 minutes per user.
Unless otherwise stated, each screen configuration is run with three seeds, and pairwise comparisons use Welch's $t$-test over seeds without correction for multiple comparisons.
The sequential development comparisons in Table~\ref{tab:ladder_screens} use three seeds per row and two-sided $t$-tests with seed variance pooled across 19 three-seed screens.
Their $p$-values are Holm-corrected across the seven comparisons.

\subsection{Baselines}
\label{sec:baselines}
\emph{BCG-FM.} We evaluate BCG-FM with its session transformer and a ridge probe. Our session-transformer run gives a person-level test
\ac{MAE} of 3.25 years, compared with the published 3.26 years \citep{kjaer2026bcg}.

\emph{Foundation models.} We evaluate frozen features from two general-purpose time-series models, MOMENT-1-large
\citep{pmlr-v235-goswami24a} and Chronos-Bolt-base \citep{ansari2024chronos}, and a foundation model for \acs{PPG},
PaPaGei-S \citep{pillai2025papagei}. MOMENT and Chronos-Bolt read the
3{,}840 samples of a minute without resampling. For PaPaGei-S, we band-pass each minute to 0.5--12\,Hz, the band the
model was trained on, cut it into six 10-second pieces and resample each piece to 125\,Hz.

\emph{Signal features and device summaries.} We also evaluate 21 hand-made signal features and device summaries
(heart rate, breathing rate, heart-rate variability (RMSSD) and sleep).
The hand-made features describe each minute after scaling it to zero mean and unit variance, which removes the
signal amplitude. They comprise the log power in seven frequency bands between 0.1 and 32\,Hz, the breathing and
heart rates with the regularity of each rhythm, four statistics of the beat-to-beat intervals (mean, SDNN, RMSSD and
beat count), five measures of movement and the variation of breath amplitude.
The device reports one value of each summary per minute. We drop minutes that lack a value.

For these comparisons, we average each feature set, including BCG-FM 2 features, over all available minutes per user.
We fit separate ridge probes on the same users, extending the grid to $\alpha\le10^{5}$.

\section{Experiments and Results}
\label{sec:results}
\subsection{Data}
\label{sec:data}
All recordings come from one sleep-monitoring device, the Eight Sleep Pod. We draw from the same recording source as BCG-FM.
The pretraining and downstream sets are disjoint by user and bed sensor.

\paragraph{Pretraining set.}
After excluding downstream and screen-probe users and their sensors, the pretraining source contains 122.3M minutes from 82.7k users over 251k nights (Table~\ref{tab:cohort}).
The minutes pass the same signal-quality filter for motion artifacts and signal dropout as in the original BCG-FM~\citep{kjaer2026bcg}.
The screen probe uses 1{,}000 users from BCG-FM's validation split list (Section~\ref{sec:screens}). The sampler requires at least two nights from each user it draws.

\paragraph{Downstream set.}
The downstream set is the healthy age cohort of BCG-FM \citep{kjaer2026bcg}, with its training, validation, and test
splits (Table~\ref{tab:cohort}). BCG-FM selects it with a Health Status Score (HSS) \citep[Appendix~B]{kjaer2026bcg},
based on a health survey with adjustments for sleep and exercise. Each bed sensor belongs to one split.

We use the same 36.8M complete minutes as BCG-FM, with up to 720 per night. The label is the user's age on that night.
The age gap is the predicted age minus that label. We report age-estimation results for users aged 18--70 (4{,}646 of the 4{,}708 test users).

\begin{table}[!t]
\centering\small
\setlength{\tabcolsep}{3pt}
\begin{tabular}{@{}lrrcrr@{}}
\toprule
Split & Users & Nights & Age & Women & Days\\
\midrule
Pretrain & 82.7k & 251k & 41.1 & 41.1\% & 91\\
\midrule
Train & 3{,}372 & 20{,}172 & 42.2 & 26.5\% & 65\\
Validation & 1{,}071 & 6{,}636 & 41.3 & 31.3\% & 66\\
Test & 4{,}708 & 28{,}247 & 40.9 & 26.4\% & 65\\
\bottomrule
\end{tabular}
\caption{\textbf{Pretraining set and downstream splits.} Nights are person-nights. Age is the mean in years.
Days is the median span from a user's first to last night. The median downstream user has six nights.}
\label{tab:cohort}
\end{table}

The downstream splits have similar mean ages and median recording spans.

\subsection{Age Estimation}
\label{sec:age_estimation}
\begin{table}[!t]
\centering
\small
\setlength{\tabcolsep}{3pt}
\resizebox{\columnwidth}{!}{\begin{tabular}{@{}lccl@{}}
\toprule
Model & Validation & Test [95\% \acs{CI}] & $\Delta$ [95\% \acs{CI}] \\
\midrule
\multicolumn{4}{@{}l}{\emph{Ridge probe, mean over all available minutes}} \\
Device summaries & 7.12 & 7.63 [7.48, 7.78] & +4.38 [4.22, 4.54]*** \\
Hand-made features & 6.57 & 7.02 [6.88, 7.17] & +3.77 [3.62, 3.93]*** \\
PaPaGei-S & 6.14 & 6.32 [6.18, 6.45] & +3.07 [2.92, 3.22]*** \\
Chronos-Bolt & 5.64 & 5.84 [5.71, 5.97] & +2.59 [2.46, 2.73]*** \\
MOMENT & 5.41 & 5.92 [5.77, 6.09] & +2.67 [2.52, 2.83]*** \\
BCG-FM 2 & \textbf{3.23} & \textbf{3.25} [3.16, 3.32] & -- \\
\midrule
\multicolumn{4}{@{}l}{\emph{Ridge probe, mean of nightly means}} \\
BCG-FM & 3.79 & 3.72 [3.62, 3.81] & +0.45 [0.38, 0.52]*** \\
BCG-FM 2 & \textbf{3.25} & \textbf{3.27} [3.19, 3.35] & -- \\
\midrule
\multicolumn{4}{@{}l}{\emph{Session transformer, minute sequence}} \\
BCG-FM & 3.25 & 3.25 [3.17, 3.34] & +0.28 [0.22, 0.34]*** \\
BCG-FM 2 & \textbf{2.88} & \textbf{2.97} [2.89, 3.04] & -- \\
\bottomrule
\end{tabular}}
\caption{\textbf{Age error (person-level \acs{MAE}, years) on 4{,}646 test users aged 18--70.}
The first group uses per-user means over all minutes. The second group uses means of nightly means
(up to 720 minutes per night). Each encoder uses its own validation-selected session transformer.
$\Delta$ is the row's MAE minus BCG-FM 2's within the same group. Wilcoxon signed-rank tests compare paired user-level absolute errors,
with Holm correction over all seven comparisons.}
\label{tab:headline}
\end{table}
\noindent With ridge probes on per-user features averaged over all available minutes, BCG-FM 2 has a test \acs{MAE} of 3.25 years,
compared with 5.84 years for Chronos-Bolt, the best baseline in that group (Table~\ref{tab:headline}).
For the two BCG encoders, we also average features within each night and then across a user's nights.
These ridge probes give a test \acs{MAE} of 3.27 years for BCG-FM 2 and 3.72 years for BCG-FM, a reduction of 0.45 years.

\begin{figure}[!t]
\centering
\includegraphics[width=\columnwidth]{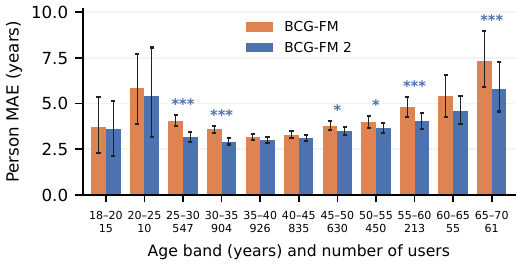}
\caption{\textbf{Test person-level \acs{MAE} by age band with the ridge probe.}
Same BCG ridge read-outs and test users as Table~\ref{tab:headline}. User counts are below each band.
Error bars show 95\% user-bootstrap intervals. Paired bootstrap tests compare the encoders, with Holm correction over the 11 bands.}
\label{fig:ridge_age}
\end{figure}

Figure~\ref{fig:ridge_age} shows how the ridge-probe gain varies with age.
BCG-FM 2 has a lower \ac{MAE} in every age band, with the largest reduction at ages 65--70 (1.55 years).
The differences remain significant after Holm correction in the bands covering 25--35, 45--60 and 65--70 years.

With a separate session transformer for each encoder, test \acs{MAE} is 2.97 years for BCG-FM 2 and
3.25 years for BCG-FM, a reduction of 0.28 years (Table~\ref{tab:headline}).

Averaging more nights lowers the error of both encoders (Fig.~\ref{fig:nights} and appendix Table~\ref{tab:nights}).
With ridge probes, BCG-FM 2's one-night error is close to BCG-FM's six-night error (3.72 vs.\ 3.73 years).
With session transformers, BCG-FM 2 has lower error at two nights than BCG-FM at six (3.14 vs.\ 3.26 years).
Using all available nights in this subset, the errors are similar to the full-test results.
BCG-FM 2 and BCG-FM give 2.96 and 3.25 years with session transformers and 3.27 and 3.72 years with ridge probes, respectively.

\subsection{Comparison with Other Age Estimators}
\label{sec:comparison}
\begin{table}[t]
\centering\small
\setlength{\tabcolsep}{2.5pt}
\resizebox{\columnwidth}{!}{\begin{tabular}{@{}lllrrr@{}}
\toprule
Model & Signal & Setting & Evaluation cohort & \acs{MAE} & $R^2$\\
\midrule
PpgAge \citep{miller2025wearable} & \acs{PPG} & Wearable & Healthy & 2.43 & --\\
\acs{PPG} model \citep{abbaspourazad2023large} & \acs{PPG} & Wearable & General & 3.19 & --\\
ECGFounder \citep{li2025electrocardiogram} & 12-lead \acs{ECG} & Clinical & MIMIC-IV-ECG & 8.65 & --\\
ECG-age \citep{lima2021deep} & 12-lead \acs{ECG} & Clinical & CODE holdout & 8.38 & 0.71$^\dagger$\\
Sleep age \citep{brink2022age} & \acs{PSG} & Mixed & Mixed PSG cohorts & 5.80$^\ddagger$ & 0.70$^\dagger$\\
SleepFM \citep{thapa2026multimodal} & \acs{PSG} & Clinical & Stanford patients & 7.33 & 0.77\\
\midrule
BCG-FM (our run) & \acs{BCG} & Ambient & Healthy & 3.25 & 0.78\\
\textbf{BCG-FM 2 (ours)} & \acs{BCG} & Ambient & Healthy & \textbf{2.97} & \textbf{0.81}\\
\bottomrule
\end{tabular}}
\caption{\textbf{Age-estimation results across signals.}
The two \acs{BCG} rows report our evaluation on the same 4{,}646 test users aged 18--70.
$^\ddagger$MAE averaged over five-year age bands. $^\dagger$Squared Pearson correlation.}
\label{tab:compare}
\end{table}
BCG-FM 2's error lies between those reported for the two wearable \ac{PPG} models (Table~\ref{tab:compare}).
Differences in cohorts, age ranges, health definitions and recording protocols limit direct comparison across studies.
The result shows that ambient bed \acs{BCG} recorded during habitual sleep at home can support a person-level \ac{MAE}
below three years when predictions are averaged across nights in this selected healthy cohort.

\subsection{Sequential Design Changes}
\label{sec:sources_of_the_gain}
Tables~\ref{tab:ladder_screens}--\ref{tab:ladder_downstream} trace sequential changes adopted during development.
Some steps change several settings, so the differences do not isolate individual components.
\begin{table}[!t]
\centering\footnotesize
\setlength{\tabcolsep}{3pt}
\begin{tabular}{@{}lrr@{}l@{}}
\toprule
Pretraining, 10k-step screens & \acs{MAE} & $\Delta$ &\\
\midrule
ResNet-18, BatchNorm, 4 global windows & 6.44 & &\\
\emph{Architecture and window sampling} & & $-$0.59 &\\
+ GroupNorm and weight standardization & 6.15 & $-$0.29 & $^{***}$\\
+ attention pooling & 6.01 & $-$0.14 & $^{***}$\\
+ \acs{SE}, 4 local windows of 15\,s & 5.91 & $-$0.10 & $^{**}$\\
Local windows of 30\,s & 5.85 & $-$0.06 & $^{*}$\\
\emph{Training} & & $-$0.34 &\\
$\tau=0.03$, weight-decay exclusions & 5.78 & $-$0.07 & $^{*}$\\
Cosine $\rightarrow$ \acs{WSD} scheduler & 5.66 & $-$0.12 & $^{***}$\\
NAdamW $\rightarrow$ SOAP & 5.51 & $-$0.15 & $^{***}$\\
\bottomrule
\end{tabular}
\caption{
\textbf{Pretraining screens.} Screen-probe \acs{MAE} (years), mean of three seeds after 10k steps.
Changes are cumulative. $\Delta$: current minus previous rounded \acs{MAE}. Italic rows sum changes within each group.
Initial: $\tau=0.07$, NAdamW (lr=$10^{-3}$, wd=0.04), cosine.
The exclusions remove biases and normalization parameters from weight decay.
SOAP (lr=$3\times10^{-3}$, wd=0.0133, $\beta_1=\beta_2=0.95$). \acs{WSD} (final 20\% decay).
Two-sided $t$-tests use pooled seed \acs{SD} 0.035 (38 df, Section~\ref{sec:screens}),
with Holm correction over seven comparisons.}
\label{tab:ladder_screens}

\par\medskip
\centering\footnotesize
\setlength{\tabcolsep}{3pt}
\resizebox{\columnwidth}{!}{\begin{tabular}{@{}lrr@{}lrr@{}l@{}}
\toprule
Pretraining, full runs & \acs{ST} & $\Delta$ && Ridge & $\Delta$ &\\
\midrule
ResNet-18, mean pooling, 4 global windows & 3.42 & && 3.82 & &\\
+ local windows, encoder, $\tau$, weight decay & 3.04 & $-$0.38 & $^{***}$ & 3.33 & $-$0.49 & $^{***}$\\
+ SOAP, \acs{WSD} scheduler, batch 4{,}096 & 3.04 & 0.00 && 3.23 & $-$0.10 &\\
+ staged cooldown & 3.02 & $-$0.02 && 3.25 & 0.02 &\\
\bottomrule
\end{tabular}}
\caption{
\textbf{Full pretraining runs with the BCG-FM downstream recipe.} Validation \acs{MAE} (years) on 1{,}064 users aged 18--70.
Session-transformer results use the BCG-FM read-out and average three head seeds. Changes are cumulative. $\Delta$ is the current minus the previous rounded \acs{MAE}.
BCG ridge read-out as in Table~\ref{tab:headline}.
First run: BatchNorm ($\tau=0.07$, wd=$10^{-4}$).
Second: GroupNorm + weight standardization + SE + attention pooling ($\tau=0.03$, wd=0.04).
Two-sided paired user bootstrap (2{,}000 resamples), Holm-corrected over three comparisons per column.
Unmarked comparisons have $p>0.05$.}
\label{tab:ladder}

\par\medskip
\centering\footnotesize
\setlength{\tabcolsep}{3pt}
\begin{tabular}{@{}lrr@{}l@{}}
\toprule
Downstream & \acs{MAE} & $\Delta$ &\\
\midrule
Our encoder, BCG-FM recipe & 3.02 & &\\
+ raw features & 2.96 & $-$0.06 &\\
+ batch 256 & 2.92 & $-$0.04 & $^{*}$\\
+ one-year age bins & \textbf{2.90} & $-$0.02 &\\
\bottomrule
\end{tabular}
\caption{
\textbf{Changes to the BCG-FM session transformer recipe.} Same validation users and mean over the same three head seeds as Table~\ref{tab:ladder}.
Initial read-out: BCG-FM recipe (z-scored features, batch 64). Changes are cumulative. $\Delta$ as in Table~\ref{tab:ladder}.
Paired bootstrap as in Table~\ref{tab:ladder}, Holm-corrected over three comparisons (raw features: $p=0.13$).}
\label{tab:ladder_downstream}
\end{table}

We first screened pretraining choices in 10k-step runs (Table~\ref{tab:ladder_screens}).
GroupNorm with weight standardization, attention pooling, \ac{SE} and local-window sampling together lowered screen \ac{MAE} by 0.59 years.
Changing the temperature and which parameters receive weight decay, then adopting \ac{WSD} and SOAP, lowered it by a further 0.34 years.

We then tested selected configurations from the screens in full-scale pretraining, keeping the BCG-FM downstream recipe fixed
(Table~\ref{tab:ladder}). The combined encoder, window-sampling, temperature and weight-decay changes lowered validation
\ac{MAE} by 0.38 years with the session transformer and 0.49 years with the ridge probe.
Adding SOAP, \ac{WSD} and a doubled pretraining batch left session-transformer \ac{MAE} unchanged and lowered ridge \acs{MAE} by 0.10 years.
With staged cooldown, session-transformer \acs{MAE} fell by 0.02 years and ridge \acs{MAE} rose by 0.02 years.

Finally, we adapted downstream training to the final frozen encoder (Table~\ref{tab:ladder_downstream}).
Removing BCG-FM's embedding z-scoring lowered mean validation \ac{MAE} by 0.06 years (Holm-adjusted $p=0.13$).
Increasing its training batch to 256 lowered \ac{MAE} by a further 0.04 years.
Replacing decade bins with one-year bins lowered the three-seed mean validation \acs{MAE} from 2.92 to 2.90 years.
Using the selected seeds, one-year bins also lowered test \acs{MAE} in the youngest and oldest age bands.

\subsection{Local-Window Design}
\label{sec:window_design}
\begin{figure}[!t]
\centering
\includegraphics[width=\columnwidth]{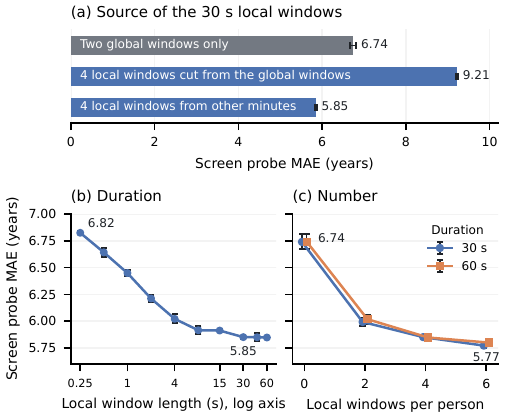}
\caption{
\textbf{Window-design comparisons in short pretraining runs with two global windows.} Values are the mean and \acs{SD} of \acs{MAE} on the screen probe across three seeds.
(a) Source of four 30-second local windows: cut from the two global windows or taken from other minutes, against two global windows alone. (b) Local-window duration with four local windows. (c) Number of local windows, for local windows of 30 and 60 seconds.}
\label{fig:locals}
\end{figure}
\noindent Sampling local windows from different minutes lowers screen \ac{MAE} relative to crops of the global windows
and to using only global windows (Fig.~\ref{fig:locals}a).
Increasing local-window duration helps up to about 30 seconds (Fig.~\ref{fig:locals}b),
and adding more local windows also lowers the error (Fig.~\ref{fig:locals}c).
Six 30-second local windows reduced screen \acs{MAE} by a further 0.08 years. We used four for full-scale pretraining.

\subsection{Training Speed and Memory}
\label{sec:training_cost}
\begin{table}[!t]
\centering\small
\setlength{\tabcolsep}{2.5pt}
\resizebox{\columnwidth}{!}{\begin{tabular}{@{}lrrrrr@{}}
\toprule
Encoder & Tokens & Params & Probe & Step & Memory\\
\midrule
EfficientNet (BCG-FM) & 60 & 3.15M & 5.99 & 650\,ms & 12.6\,GiB\\
EfficientNet, stride 32 & 120 & 3.15M & 5.79 & 1{,}222\,ms & 22.0\,GiB\\
Our encoder, no attention pooling & 120 & 3.93M & 5.96 & 238\,ms & 8.3\,GiB\\
Our encoder (BCG-FM 2) & 120 & 8.14M & \textbf{5.78} & 356\,ms & 12.5\,GiB\\
\bottomrule
\end{tabular}}
\caption{\textbf{Training step time and peak \acs{GPU} memory of the encoders with the BCG-FM 2 window recipe.}
The first row uses the BCG-FM encoder at the published resolution.
Tokens: tokens per minute. Params: encoder parameters, excluding projection heads.
Probe: screen \acs{MAE} (years) after 10k steps, mean of 3 seeds.
All rows use the screen recipe of the $\tau=0.03$ row of Table~\ref{tab:ladder_screens} (NAdamW, cosine schedule), before the change to \acs{WSD} and SOAP.
We report median step time after compilation and peak allocated memory on one A10G \acs{GPU} in bfloat16, with 256 users per step.
Both EfficientNet rows use activation checkpointing.}
\label{tab:cost}
\end{table}
Table~\ref{tab:cost} compares encoder accuracy and resource use with the BCG-FM 2 window recipe on one A10G \ac{GPU}.
Our encoder has 2.6 times as many parameters as the BCG-FM EfficientNet.
At 120 tokens per
minute, the EfficientNet training step takes 3.4 times as long as our encoder's step, and our encoder uses 43\% less peak memory.
The EfficientNet step at the published 60 tokens takes 1.8 times
as long as our encoder's step at 120 tokens.
Adding attention pooling increases step time from 238 to 356\,ms and lowers screen \acs{MAE} from 5.96 to 5.78 years
(three seeds each, Welch's $t$-test $p=0.01$).

\section{Conclusion}
\label{sec:conclusion}
BCG-FM 2 uses natural variation across minutes and nights of bed \acs{BCG} to learn features informative about age.
Its poly-window design matches short crops to whole minutes from the same user, aiming to retain information that persists across nights.
With the revised encoder and training recipe, both read-outs reduce age error relative to BCG-FM and need fewer nights to reach its six-night accuracy.
Using bed \acs{BCG} recorded during habitual sleep at home, the BCG-FM 2 session transformer estimates age with a person-level \acs{MAE} of
2.97 years for test users aged 18--70.

\paragraph{Limitations.}
All recordings come from one consumer sleep-monitoring device, the Eight Sleep Pod. Performance with other \acs{BCG} sensors
remains untested \citep{kjaer2026bcg}.
We use BCG-FM's age cohort, whose participants were selected as healthy using its Health Status Score \citep{kjaer2026bcg}.
This score relies largely on self-report. We did not verify diagnoses or test whether the age gap predicts clinical outcomes in this cohort.

\paragraph{Ethics and data privacy.}
All users consented to research use of de-identified data under Eight Sleep's privacy policy.

\bibliography{refs}

\clearpage
\appendix
\section{Read-out Settings}
\label{app:readout}
\begin{center}
\captionsetup{type=table}\small
\setlength{\tabcolsep}{2pt}
\resizebox{\columnwidth}{!}{\begin{tabular}{@{}lll@{}}
\toprule
& BCG-FM & BCG-FM 2\\
\midrule
Sequence & One night, $\le$ 720 min & One night, $\le$ 720 min\\
Input & Standardized features & \textbf{Raw features}\\
Batch & 64 & \textbf{256}\\
Model & Session transformer & Session transformer\\
Age bins & 10 years (10 bins) & \textbf{1 year (100 bins)}\\
Loss & DecadeCE, $\sigma=5$ & DecadeCE, $\sigma=5$\\
Decoding & Interpolated median & Interpolated median\\
Optimizer & AdamW, $10^{-4}$, cosine & AdamW, $10^{-4}$, cosine\\
Stopping & Validation \acs{MAE}, patience 8 & Validation \acs{MAE}, patience 8\\
Seed & Best validation MAE of 5 & Best validation MAE of 5\\
Ridge probe input & Mean of nightly means & Mean of nightly means\\
Ridge probe $\alpha$ & Chosen on validation & Chosen on validation\\
\bottomrule
\end{tabular}}
\caption{\textbf{Downstream read-outs of BCG-FM and BCG-FM 2 in our runs.} The BCG-FM column
follows its published session transformer and released code. Bold: settings that BCG-FM 2 changes.}
\label{tab:downstream}
\end{center}

\section{Encoder}
\label{app:encoder}
\begin{center}
\captionsetup{type=table}\small
\setlength{\tabcolsep}{3pt}
\resizebox{\columnwidth}{!}{\begin{tabular}{@{}llrr@{}}
\toprule
Stage & Layers & Output & Params\\
\midrule
Input & breathing and cardiac channels & $2\times3{,}840$ & --\\
Stem & conv 7, stride 2, GN, ReLU, max-pool 3, stride 2 & $64\times960$ & 1.0k\\
Stage 1 & 2 blocks, 64 channels & $64\times960$ & 51k\\
Stage 2 & 2 blocks, 128 channels, stride 2 & $128\times480$ & 186k\\
Stage 3 & 2 blocks, 256 channels, stride 2 & $256\times240$ & 740k\\
Stage 4 & 2 blocks, 512 channels, stride 2 & $512\times120$ & 2.96M\\
Pooling & 2 transformer layers, LayerNorm, mean & 512 & 4.21M\\
\midrule
Total & & & 8.14M\\
\bottomrule
\end{tabular}}
\caption{\textbf{Our encoder on one minute at 64\,Hz.} Each block applies a 3-tap convolution, GN, ReLU, a second 3-tap convolution,
GN, and squeeze-and-excitation (reduction factor 16), then adds the shortcut and applies ReLU.
The first block in each of stages 2--4 uses a strided $1\times1$ convolution on the shortcut.
The stem and block convolutions are weight-standardized. GN is GroupNorm with 32 groups. Output is
channels $\times$ tokens.}
\label{tab:arch}
\end{center}

\newpage
\begin{table}[!t]
\centering\small
\setlength{\tabcolsep}{2pt}
\begin{tabular}{@{}lll@{}}
\toprule
& BCG-FM & BCG-FM 2\\
\midrule
Global windows & $2\times60$\,s & $2\times60$\,s\\
Local windows & None & $\mathbf{4\times30}$\,\textbf{s}\\
Nights & 2, within 90 days & \textbf{At least 2, any gap}\\
Positive pairs & The paired windows & \textbf{G--G and G--L}\\
Loss & InfoNCE + KoLeo & \textbf{Poly-window}\\
Temperature & 0.04 & \textbf{0.03}\\
Momentum teacher & Yes & \textbf{No}\\
Encoder & 1D EfficientNet & \textbf{ResNet-18 + attention}\\
Parameters & 3.3M (reported) & \textbf{8.14M (encoder)}\\
Tokens per minute & 60, 1\,s each & \textbf{120, 0.5\,s each}\\
Feature & 256-d & \textbf{512-d}\\
Projector & 2-layer MLP & \textbf{Linear}\\
Optimizer & Adam & \textbf{SOAP}\\
Schedule & Halved from plateau & \textbf{WSD (2 stages)}\\
Checkpoint & Early stop on probe & \textbf{Last}\\
Users per step & 4{,}096 & 4{,}096\\
\bottomrule
\end{tabular}
\caption{\textbf{Pretraining of BCG-FM, as published \citep{kjaer2026bcg}, and of BCG-FM 2.} G and L are global and local
windows. Token times indicate the spacing between consecutive tokens. Bold: settings that BCG-FM 2 changes. Halved from plateau: the learning rate is halved at the
first validation plateau and then every 30k steps, with early stopping on a probe's age error. Any gap: the sampler
sets no limit on the days between nights.}
\label{tab:view_design}
\end{table}

\section{Nights Averaged}
\label{app:nights}
\begin{center}
\captionsetup{type=table}
\small
\setlength{\tabcolsep}{2pt}
\begin{tabular}{@{}cccc@{}}
\toprule
Nights & BCG-FM & BCG-FM 2 & Difference \\
\midrule
\multicolumn{4}{@{}l}{\emph{Ridge probe}} \\
1 & 4.26 [4.17, 4.36] & 3.72 [3.64, 3.80] & $-$0.54 [$-$0.60, $-$0.47] \\
2 & 3.96 [3.87, 4.06] & 3.46 [3.39, 3.55] & $-$0.50 [$-$0.57, $-$0.43] \\
3 & 3.85 [3.76, 3.95] & 3.37 [3.29, 3.45] & $-$0.48 [$-$0.55, $-$0.41] \\
4 & 3.79 [3.70, 3.90] & 3.32 [3.24, 3.41] & $-$0.47 [$-$0.54, $-$0.40] \\
5 & 3.75 [3.66, 3.86] & 3.29 [3.21, 3.38] & $-$0.46 [$-$0.54, $-$0.40] \\
6 & 3.73 [3.63, 3.83] & 3.27 [3.19, 3.36] & $-$0.46 [$-$0.53, $-$0.39] \\
\midrule
\multicolumn{4}{@{}l}{\emph{Session transformer}} \\
1 & 3.86 [3.78, 3.95] & 3.37 [3.30, 3.45] & $-$0.49 [$-$0.54, $-$0.44] \\
2 & 3.53 [3.45, 3.62] & 3.14 [3.07, 3.22] & $-$0.39 [$-$0.44, $-$0.33] \\
3 & 3.40 [3.31, 3.49] & 3.05 [2.98, 3.14] & $-$0.34 [$-$0.40, $-$0.29] \\
4 & 3.33 [3.25, 3.43] & 3.01 [2.93, 3.09] & $-$0.32 [$-$0.38, $-$0.26] \\
5 & 3.29 [3.20, 3.38] & 2.98 [2.90, 3.07] & $-$0.31 [$-$0.37, $-$0.25] \\
6 & 3.26 [3.17, 3.36] & 2.96 [2.88, 3.04] & $-$0.30 [$-$0.36, $-$0.24] \\
\bottomrule
\end{tabular}
\caption{\textbf{Person-level \acs{MAE} (years) by number of nights averaged.} Values plotted in Fig.~\ref{fig:nights}
for 4{,}057 test users aged 18--70 with at least six nights. Read-outs and sampling as in
Section~\ref{sec:downstream_evaluation}. Differences are BCG-FM 2 minus BCG-FM on the same users, calculated before rounding.
Brackets give 95\% user-bootstrap intervals.}
\label{tab:nights}
\end{center}

\end{document}